\documentclass[10pt,twocolumn,letterpaper]{article}

\usepackage[pagenumbers]{cvpr}

\usepackage[T1]{fontenc}
\usepackage{placeins}

\definecolor{cvprblue}{rgb}{0.21,0.49,0.74}
\usepackage[pagebackref,breaklinks,colorlinks,allcolors=cvprblue]{hyperref}

\title{Beyond Beat Alignment: Measuring and Improving Music--Motion Coupling in 3D Dance Generation}

\author{Samir Kumar Patro \qquad Xin Li\\
Texas A\&M University
}
\hypersetup{pdfauthor={Samir Kumar Patro and Xin Li}}

\begin{document}
\maketitle
% \begin{abstract}
% Music-driven 3D dance generation produces increasingly realistic motion, yet music--motion alignment is judged largely by the Beat Alignment Score (BAS), which rewards motion-speed minima near discrete beats and leaves continuous correspondence unmeasured.
% On FineDance, real dancers score lower on BAS than existing generators.
% We introduce two interpretable measurements: Beat-Phase Locking (BPL), which measures sustained, offset-invariant phase consistency between whole-body quantity of motion and the musical beat reference, and Intensity--Motion Coupling (IMC), which measures zero-lag correspondence between smoothed movement speed and the audio root-mean-square envelope.
% Real dance on FineDance and Motorica shows original-music advantages under tempo-controlled mismatches that BAS does not reliably detect.
% Detuning or shuffling the beat intervals reduces BPL, and shifting or phase-randomizing the audio envelope reduces IMC.
% We apply these measurements in MMC-Dance, extending MACE-Dance with local attention and guidance learned from beat-phase-organized, part-level motion speeds.
% MMC-Dance improves coupling scores and music specificity on FineDance, and ablations attribute the BPL gain mainly to critic guidance and the IMC gain to local attention.
% An independent multimodal language model assessment assigns higher mean alignment ratings to MMC-Dance.
% \end{abstract}

\begin{abstract}
Music-driven 3D dance generation produces increasingly realistic motion, yet music--motion alignment is judged largely by the Beat Alignment Score (BAS), which rewards motion-speed minima near discrete beats and leaves continuous correspondence unmeasured.
On FineDance, real dancers even score lower on BAS than the existing models. We present MMC-Dance (Music-Motion Coupled Dance), which builds on MACE-Dance and combines attention masking with guidance learned from real SMPL dance through beat-phase-organized, part-level motion speeds. Together, these tie the dance's motion to the music's beat grid and intensity over time. We introduce two interpretable measurements: Beat-Phase Locking (BPL), which measures sustained, offset-invariant phase consistency between whole-body quantity of motion and the musical beat reference, and Intensity--Motion Coupling (IMC), which measures zero-lag correspondence between smoothed movement speed and the audio root-mean-square envelope. We validate both by showing that real dancers score significantly higher with their own music than with a tempo-matched mismatched song, whereas MACE-Dance shows no detectable original-music advantage. On FineDance, MMC-Dance improves BPL from 0.304 to 0.392 and IMC from 0.055 to 0.223 over MACE-Dance, outperforming the compared models on both metrics.
\end{abstract}
    
\section{Introduction}
\label{sec:intro}

Evaluating music-driven 3D dance requires measuring temporal relationships between motion and music alongside realism and diversity~\cite{li2021aichoreographer,siyao2022bailando,tseng2023edge,yang2026mace}.
Human movement research distinguishes matching a musical period from sustaining a stable movement--beat phase relationship, allowing different preferred offsets~\cite{burger2014hunting}.
Musical features also relate differently to movement across body regions~\cite{burger2013influences}, and increased bass-drum loudness can increase movement activity~\cite{vandyck2013bass}.
These findings motivate complementary assessments of rhythmic locking and movement dynamics.

The widely used Beat Alignment Score (BAS) rewards local motion-speed minima near music beats~\cite{li2021aichoreographer}, leaving continuous phase locking and intensity correspondence unmeasured.
Transflower questions beat matching as a sufficient evaluation~\cite{valle2021transflower}; EDGE observes generated motion scoring above ground truth~\cite{tseng2023edge}; and ChoreDiffusion discusses expressive timing and repetitive motion that complicate BAS interpretation~\cite{gao2026chorediffusion}.
On FineDance, MACE-Dance's Motion Expert scores 0.229 on BAS versus 0.201 for real dance~\cite{yang2026mace}.
Discrete beat coincidence therefore provides an incomplete description of music--motion correspondence.

We introduce two metrics based on whole-body quantity of motion (QoM), measured as mean joint speed.
\textbf{Beat-Phase Locking (BPL)} adapts movement-based phase analysis~\cite{burger2014hunting} to quantify sustained, offset-invariant phase locking between QoM and the musical beat-rate reference.
It detects accumulated phase drift beyond simple average-tempo agreement while accommodating different phase offsets.
\textbf{Intensity--Motion Coupling (IMC)} quantifies zero-lag temporal correspondence between smoothed whole-body motion intensity and the audio root-mean-square (RMS) envelope.
Together, the metrics describe continuous rhythmic and intensity relationships, complementing motion-quality evaluation.

Holding motion fixed, we compare original music with tempo-matched mismatches on optically captured real dance from FineDance~\cite{li2023finedance} and Motorica~\cite{alexanderson2023listen}.
BPL and IMC show original-music advantages on both datasets at the nominal significance level (unadjusted $p<0.05$).
BAS shows no detectable original-music advantage on FineDance or Motorica under the corresponding controls.
Their learned combination identifies the original soundtrack among four candidates with 45.2\%/42.6\% accuracy on FineDance/Motorica, significantly outperforming BAS's 19.0\%/29.8\% under query-song-held-out evaluation.
Temporal perturbations verify sensitivity to beat-phase drift and intensity timing, while synthetic controls distinguish these measurement targets from dance realism.
On FineDance, MMC-Dance applies the metrics to improve coupling over released MACE-Dance through local attention masking and guidance learned from beat-phase-organized, part-level speeds in real dance.
MMC-Dance increases BPL by 0.088/0.099 on FineDance/Motorica ($p<0.001$), using FineDance-trained checkpoints without Motorica fine-tuning.
A beat-band audit supports these gains with substantial component strength, and an automated MLLM assessment assigns higher mean alignment ratings to MMC-Dance on FineDance.

Our contributions are:
\begin{itemize}
    \item \textbf{Two complementary metrics.} We introduce \textbf{Beat-Phase Locking (BPL)} for sustained movement--beat phase consistency and \textbf{Intensity--Motion Coupling (IMC)} for temporal correspondence between movement intensity and the audio RMS envelope.
    \item \textbf{Controlled metric validation.} We test music specificity using real dance, tempo-controlled mismatches, original-music identification, and temporal perturbations.
    \item \textbf{MMC-Dance application.} We combine local music conditioning with beat-phase critic guidance to improve measured coupling over MACE-Dance on FineDance, with BPL gains transferring to Motorica audio.
\end{itemize}

\section{Related work}
\label{sec:related_work}

\subsection{Music-conditioned 3D dance generation}

Music-conditioned models span several generative paradigms.
FACT~\cite{li2021aichoreographer} uses a cross-modal Transformer; Transflower~\cite{valle2021transflower} combines multimodal attention with autoregressive normalizing flows; and Bailando~\cite{siyao2022bailando} composes upper- and lower-body motion codebooks with a beat-alignment reward.
Diffusion approaches include EDGE~\cite{tseng2023edge}, FineNet~\cite{li2023finedance}, and Lodge's global/local diffusion~\cite{li2024lodge}.
Beat-It~\cite{huang2024beatit} adds nearest-beat-distance and key-pose conditioning.
MMC-Dance extends MACE-Dance's BiMamba--Transformer Motion Expert~\cite{yang2026mace} with local attention and guidance learned from beat-phase-organized, part-level speeds.

\subsection{Measuring music--motion correspondence}

BAS~\cite{li2021aichoreographer} matches motion-speed minima to nearby music beats, describing event coincidence rather than movement throughout a beat cycle.
EDGE~\cite{tseng2023edge} questions its interpretation when generated dances score above ground truth.
MDSC~\cite{zhou2023mdsc} assesses stylistic compatibility through aligned embeddings, while BeatDance~\cite{yang2024beatdance} uses beat-aware contrastive learning for retrieval.
Transflower~\cite{valle2021transflower} compares matched and randomly paired music--motion beat offsets, providing a precedent for mismatch controls.
BPL and IMC instead quantify continuous phase consistency and RMS--speed correspondence; tempo-controlled mismatches test music specificity alongside these scores.

\subsection{Rhythmic entrainment and coordination}

Movement research motivates phase-aware, part-level analysis.
Burger \etal~\cite{burger2014hunting} distinguish period from phase locking, observing stable movement--beat relationships at different offsets and metrical levels.
Toiviainen and Carlson~\cite{toiviainen2022embodied} identify spontaneous dance eigenmovements at multiple metrical levels, while Su~\cite{su2016sensorimotor} finds that trunk subdivisions help observers synchronize to slower leg movements.
Neural phase synchrony during dance observation~\cite{poikonen2018naturalistic} concerns observers' brain signals and does not validate a kinematic score.
These findings motivate phase analysis without requiring every body region to mark the same beat event.

\subsection{Musical intensity and movement dynamics}

Burger \etal~\cite{burger2013influences} associate pulse clarity, percussiveness, and spectral flux with movement across body regions.
Van Dyck \etal~\cite{vandyck2013bass} find increased activity when bass-drum sound pressure is raised, and Solberg and Jensenius~\cite{solberg2017pleasurable} present movement traces alongside audio RMS around musical breakdowns and drops.
These findings motivate intensity correspondence as a complementary measurement, without establishing a universal RMS--speed law or a complete measure of musical expressiveness.

\section{Measuring music--motion coupling}
\label{sec:coupling}

We introduce Beat-Phase Locking (BPL) and Intensity--Motion Coupling (IMC) to measure complementary aspects of music--motion coupling.

Both metrics use whole-body quantity of motion (QoM), following Solberg and Jensenius~\cite{solberg2017pleasurable}.
For $J$ global joint positions $\mathbf{x}_{t,j}\in\mathbb{R}^{3}$, mean joint displacement is
\begin{equation}
    q_t = \frac{1}{J}\sum_{j=1}^{J}
    \left\|\mathbf{x}_{t+1,j}-\mathbf{x}_{t,j}\right\|_2,
    \label{eq:qom}
\end{equation}
At 30 fps, $q_t$ is proportional to mean speed; both scores are scale-invariant.
We use 24-joint SMPL for FineDance/generated motion and 21 joints for real Motorica motion, edge-padding the final displacement.

\subsection{Beat-phase locking}
\label{sec:bpl}

Beat-Phase Locking (BPL) measures sustained, offset-invariant phase locking between whole-body QoM and the musical beat-rate reference.
We adapt the filtering, analytic-phase estimation, and circular statistics of Burger \etal~\cite{burger2014hunting} from directional root position to QoM.

From librosa beat frames, we fit mean interval $I$ by regressing beat times on indices, giving $f_b=30/I$ Hz.
We mean-center $q_t$ and apply a zero-phase FFT band-pass filter centered at $f_b$ with total bandwidth $0.15f_b$.
For the resulting signal $q_b(t)$, the analytic signal is $q_b(t)+i\mathcal{H}[q_b](t)$, where $\mathcal{H}$ is the Hilbert transform; its argument gives $\phi_q(t)$.
Starting from zero at the first detected beat, the musical phase $\theta_b(t)$ advances linearly by $2\pi$ between consecutive beats.
Outside the first and last detected beats, phase is extrapolated using the fitted mean beat interval.
We define
\begin{equation}
    \mathrm{BPL}=
    \left|\frac{1}{|\mathcal{T}|}\sum_{t\in\mathcal{T}}
    \exp\!\left(i[\phi_q(t)-\theta_b(t)]\right)\right|,
    \label{eq:bpl}
\end{equation}
where $\mathcal{T}$ excludes four seconds at each end of the clip to reduce boundary effects.
BPL lies in $[0,1]$, with high scores for concentrated phase differences.
Adding a constant offset $c$ multiplies the circular mean by $e^{ic}$ without changing its magnitude, accommodating different preferred phases.

A frequency mismatch $\delta f=f_q-f_b$ accumulates phase drift $2\pi\delta f\,\tau$ over time $\tau$, enabling sensitivity beyond average-tempo agreement.
Finite-window scores need not vary monotonically with detuning; phase consistency describes correspondence rather than causal synchronization.

\subsection{Intensity--motion coupling}
\label{sec:imc}

Solberg and Jensenius~\cite{solberg2017pleasurable} present group QoM alongside audio RMS around musical breakdowns and drops.
Motivated by these observations, we define Intensity--Motion Coupling (IMC) to quantify zero-lag temporal correspondence between smoothed whole-body motion intensity and the audio RMS envelope.
Let $a_t$ be the linear audio RMS envelope, extracted at 30 frames per second from mono audio sampled at 15,360 Hz, using 2,048-sample windows and a 512-sample hop.
We smooth both signals with the same Gaussian kernel $G_\sigma$, with $\sigma=15$ frames (0.5 s) and reflected boundaries, and compute
\begin{equation}
    \mathrm{IMC}=\operatorname{corr}_{t}
    \bigl((G_\sigma*q)_t,\,(G_\sigma*a)_t\bigr),
    \label{eq:imc}
\end{equation}
where $\operatorname{corr}$ denotes Pearson correlation at zero lag.
IMC lies in $[-1,1]$ for nonconstant signals, with positive values indicating corresponding rises and falls in movement and acoustic intensity.
It uses the full clip without trimming or lag search.
RMS supplies an acoustic-intensity proxy; IMC measures its zero-lag correspondence with movement and has no general shift invariance.

\subsection{Real-dance validation}
\label{sec:coupling_validation}

Holding motion fixed, we test music specificity by contrasting a metric $S$ under original music $m$ and three mismatched excerpts $\widetilde m_\ell$ from other pieces:
\begin{equation}
    \Delta_S=S(\mathbf{x},m)
    -\frac{1}{3}\sum_{\ell=1}^{3}S(\mathbf{x},\widetilde m_\ell).
    \label{eq:coupling_specificity}
\end{equation}
Mismatches are selected by tempo proximity, allowing half/double-tempo equivalence.
For BPL and BAS, mismatched grids are rescaled to the original fitted interval; BPL's motion filter remains fixed, controlling mean beat frequency.
BAS uses motion-speed minima and a Gaussian beat-distance kernel with variance nine frames squared.

We evaluate 84 FineDance excerpts from 19 songs and 289 non-overlapping Motorica excerpts from 52 pieces, all 34 seconds long~\cite{li2023finedance,alexanderson2023listen}.
Clips/performances are averaged within equally weighted songs/pieces.
We use unit-bootstrap intervals and paired one-sided sign-flip tests of $\Delta_S>0$.
FineDance BPL/IMC use 100,000 bootstrap resamples and all $2^{19}$ sign flips; other mismatch and music-side control tests use 10,000 resamples/assignments, with a plus-one correction for sampled sign flips.
All $p$-values are unadjusted, with nominal significance at $p<0.05$.

% Generated from saved experiment outputs; see scripts/build_metric_validation_tables.py.
\begin{table*}[t]
\centering
\caption{\textbf{Real-dance original versus tempo-matched mismatches.} $\Delta$ is the paired original-minus-mismatched advantage; 95\% CIs bootstrap equally weighted units: 19 FineDance songs or 52 Motorica pieces. FineDance BPL/IMC use 100,000 bootstrap resamples and all $2^{19}$ one-sided sign flips; other rows use 10,000 of each. $p$ is the unadjusted paired one-sided test value. BPL/BAS mismatch beat grids are rescaled to the original fitted beat interval. BAS is from the same real-dance mismatch-control pipeline. \textbf{Advantage detected?}: Yes requires $\Delta>0$ and unadjusted $p<0.05$; No indicates insufficient evidence. Differences use unrounded values.}
\label{tab:coupling_validation}
\small
\begin{tabular*}{\linewidth}{@{\extracolsep{\fill}}lrrrrrc@{}}
\toprule
Dataset & Original & Mismatched & $\Delta$ & 95\% CI & $p$ & \shortstack{Advantage\\detected?} \\
\midrule
\multicolumn{7}{l}{\textbf{BPL}} \\
FineDance & 0.459 & 0.420 & $+0.039$ & $[+0.013,\,+0.065]$ & 0.0055 & Yes \\
Motorica & 0.420 & 0.384 & $+0.037$ & $[+0.018,\,+0.055]$ & 0.0002 & Yes \\
\midrule
\multicolumn{7}{l}{\textbf{IMC}} \\
FineDance & 0.219 & 0.092 & $+0.127$ & $[+0.015,\,+0.228]$ & 0.0196 & Yes \\
Motorica & 0.180 & 0.011 & $+0.169$ & $[+0.125,\,+0.214]$ & 0.0001 & Yes \\
\midrule
\multicolumn{7}{l}{\textbf{BAS}} \\
FineDance & 0.211 & 0.214 & $-0.002$ & $[-0.023,\,+0.018]$ & 0.5856 & No \\
Motorica & 0.240 & 0.238 & $+0.002$ & $[-0.007,\,+0.011]$ & 0.3148 & No \\
\bottomrule
\end{tabular*}
\end{table*}

BPL and IMC detect significant original-music advantages on both datasets (\cref{tab:coupling_validation}): $\boldsymbol{+0.039/+0.037}$ for BPL and $\boldsymbol{+0.127/+0.169}$ for IMC on FineDance/Motorica.
BAS shows no detectable advantage under the same controls ($p=0.5856/0.3148$).
The comparison establishes music specificity beyond mean-tempo agreement for the two continuous measurements.

\paragraph{Original-music identification.}
Ranking the original soundtrack against the same three mismatches provides a four-way discrimination test (chance: 25\%).
BPL achieves 39.3\%/34.9\% accuracy on FineDance/Motorica, IMC 42.9\%/38.4\%, and BAS 19.0\%/29.8\%.
A learned BPL+IMC combination reaches \textbf{45.2\%/42.6\%}, significantly outperforming BAS by 26.2/12.8 percentage points ($p=0.0049/0.0027$).

Single metrics rank raw scores; the combination uses training-standardized scores and L2-regularized four-candidate softmax regression without an intercept (L-BFGS-B, zero initialization).
Outer folds hold out every query from one song/piece; five-group inner query-song cross-validation selects $\lambda\in\{10^{-4},10^{-3},10^{-2},10^{-1},1,10\}$ by held-out negative log likelihood.
Standardization uses training candidates only.
Accuracy weights clips equally with expected credit for ties; paired two-sided tests use 10,000 song-level sign flips.
Query music can recur as a training mismatch (18/19 FineDance and 49/52 Motorica folds), so evaluation holds out query songs within a fixed candidate pool.
Tests condition on that pool and the fitted predictions.

\subsection{Controlled temporal validation}
\label{sec:bpl_validation}
\label{sec:imc_validation}

% Selected rows from tempo_detune.tex, bpl_surrogates.tex, and imc_surrogates.tex.
\begin{table*}[t]
\centering
\caption{\textbf{Temporal controls on real dance.} Motion is fixed. $\Delta$ is original minus control score; $p$ is the unadjusted one-sided song/piece-level sign-flip value. A positive $\Delta$ with $p<0.05$ indicates a nominal original-timing advantage. Original BPL is 0.459/0.420 and IMC is 0.219/0.180 on FineDance/Motorica. Detuning changes beat interval and recenters the filter; beat-deviation surrogates keep the original filter fixed. Protocols are in \cref{sec:bpl_validation}.}
\label{tab:temporal_controls}
\small
\begin{tabular*}{\linewidth}{@{\extracolsep{\fill}}lrrrrrr@{}}
\toprule
 & \multicolumn{3}{c}{FineDance} & \multicolumn{3}{c}{Motorica} \\
\cmidrule(lr){2-4}\cmidrule(lr){5-7}
Control & Score & $\Delta$ & $p$ & Score & $\Delta$ & $p$ \\
\midrule
\multicolumn{7}{l}{\textbf{BPL: beat timing}} \\
Matched-tempo metronome & 0.455 & $+0.003$ & 0.3476 & 0.412 & $+0.009$ & 0.1804 \\
Interval detuning $-1\%$ & 0.396 & $+0.063$ & 0.0117 & 0.368 & $+0.052$ & 0.0002 \\
Interval detuning $+1\%$ & 0.371 & $+0.088$ & 0.0044 & 0.369 & $+0.052$ & 0.0006 \\
IAAFT beat deviations & 0.441 & $+0.017$ & 0.0443 & 0.387 & $+0.033$ & 0.0001 \\
\midrule
\multicolumn{7}{l}{\textbf{IMC: intensity timing}} \\
Circular RMS shift & $-0.031$ & $+0.250$ & 0.0030 & $-0.032$ & $+0.211$ & 0.0001 \\
Contiguous same-song RMS & 0.076 & $+0.143$ & 0.0136 & 0.006 & $+0.174$ & 0.0001 \\
IAAFT RMS & $-0.008$ & $+0.227$ & 0.0020 & 0.000 & $+0.179$ & 0.0001 \\
\bottomrule
\end{tabular*}
\end{table*}

\paragraph{Beat-phase timing.}
BPL detects accumulated tempo drift and the temporal organization of beat deviations (\cref{tab:temporal_controls}).
Detuning the fitted beat interval by either $-1\%$ or $+1\%$ significantly reduces BPL on both datasets, with original-minus-control effects of 0.052--0.088.
For interval $I$, detuning $e$ sets $I_e=I(1+e/100)$; negative $e$ gives faster beats.
We recenter the motion filter at $30/I_e$ Hz and retain four-second end trims.
The matched-tempo metronome gives no detectable difference from original beats: BPL permits stable phase relationships at a regular tempo.

A second control changes deviations $d_k$ around the fitted trend $b_k=a+Ik+d_k$, keeping motion and its original filter fixed.
Iterative amplitude-adjusted Fourier transform (IAAFT) surrogates start from a permutation and alternate Fourier-amplitude and amplitude-rank projections for 30 iterations.
They preserve the deviation distribution and approximately its spectrum; all evaluated beat sequences remain strictly increasing.
Averaging 200 surrogates per clip, original BPL exceeds the control by $+0.017/+0.033$ ($p=0.0443/0.0001$), significant on both datasets under the stated nominal criterion.

\paragraph{Intensity timing.}
IMC significantly decreases under circular shifts, contiguous same-song shifts, and IAAFT RMS surrogates on both datasets (\cref{tab:temporal_controls}).
Circular shifts roll smoothed RMS at all integer offsets from four seconds through $T-4$ seconds for clip duration $T$.
The same-song control samples 200 contiguous windows starting at least five seconds from the original start and smooths each separately, avoiding circular-wrap seams while allowing overlap with the original excerpt.
IAAFT uses 200 raw-RMS surrogates with 30 iterations, followed by the unchanged smoothing and correlation.
Surrogate scores are averaged within clips before song/piece aggregation.
Across these controls, original-minus-control effects are 0.143--0.250 on FineDance and 0.174--0.211 on Motorica ($p\leq0.0136$), establishing sensitivity to the original intensity timing.

\paragraph{Synthetic controls.}
Translating a fixed pose isolates the targeted correspondence from dance realism.
For detected beat phase $\theta(t)$, horizontal sway $d_x=0.15\sin(\theta/2)$ metres reaches BPL 0.989/0.974 with IMC near zero.
Vertical bounce $d_y=0.05(1-\cos\theta)$ metres reaches BPL 0.772/0.685 despite only 0.02\%/0.03\% of QoM variance lying in the beat band.
For an intensity control, the pose follows a horizontal circle of radius 0.3 metres, with angular increments $0.15\max(a_t,0)/\max_s a_s$ radians from raw RMS.
Its IMC is approximately 1.000 on both datasets.
These controls demonstrate the metrics' distinct targets and motivate reporting beat-band strength alongside phase consistency (\cref{sec:band_audit}).

\section{MMC-Dance}
\label{sec:mmc_dance}

\begin{figure*}[t]
    \centering
    \includegraphics[width=\linewidth]{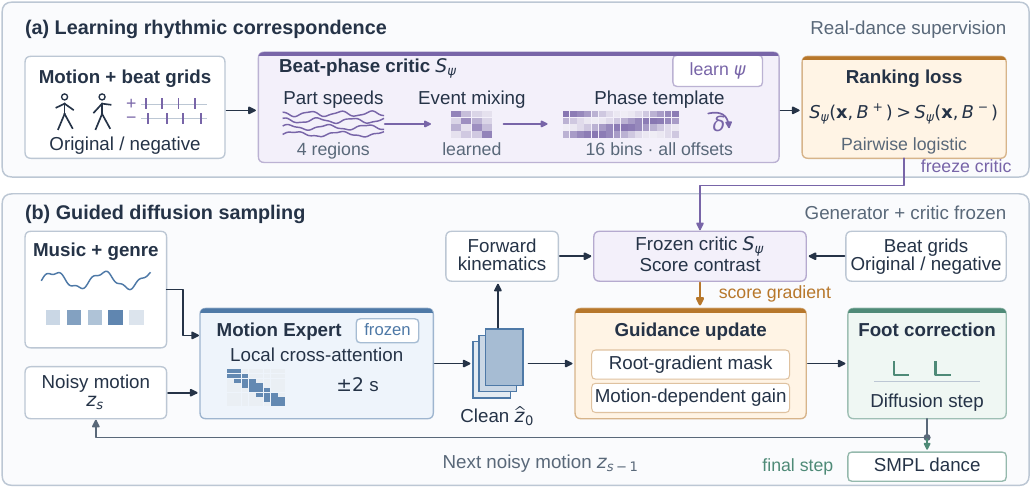}
    \caption{\textbf{MMC-Dance overview.} (a) The critic learns beat-phase patterns from real dance by ranking original beat grids above perturbed or other-song grids. (b) The Motion Expert predicts motion using local music attention. Critic gradients pass through forward kinematics to update this prediction, followed by foot-contact correction and a diffusion step. Both networks keep their weights fixed during sampling; guidance changes only the predicted motion. Signals and matrices are schematic.}
    \label{fig:mmc_overview}
\end{figure*}

MMC-Dance generates SMPL motion from music features and a genre label using the pretrained MACE-Dance Motion Expert~\cite{yang2026mace}.
We combine local cross-modal attention with a critic learned from beat-phase-organized, part-level QoM in real dance.
The generator remains fixed, and the critic is frozen after training (\cref{fig:mmc_overview}).

\subsection{Temporally local music conditioning}
\label{sec:local_conditioning}

Local conditioning associates motion with nearby musical events while allowing anticipation and delayed responses.
Motivated by FlowerDance's frame-aligned fusion~\cite{yang2025flowerdance}, every dance-decoder cross-modal attention layer restricts each motion query to music features within $\pm60$ frames ($\pm2$ s at 30 fps).
The music encoder retains global context; \cref{sec:ablations} tests the mask's contribution.

\subsection{Beat-phase-organized motion critic}
\label{sec:rhythmic_critic}

The critic models activity across the legs, arms, torso, and head within the musical beat cycle.
We Gaussian-smooth pelvis-relative joint trajectories with a two-frame standard deviation, average central-difference joint speeds within each region, and normalize each QoM signal by its clip-wise RMS.
This normalization lets the critic model the temporal distribution of activity across regions.
Four event channels are learned as nonnegative linear combinations of these signals, with softplus-parameterized weights.

To compare patterns across beat durations, we resample complete intervals lasting 4--60 frames into $P=16$ phase bins, averaging four equally spaced samples per bin.
Averaging valid intervals yields a profile $h_{p,e}$, normalized to mean one over phase for each event channel $e$.
With a learned, channel-wise zero-mean template $U_{p,e}$ and $E=4$ channels, the score is
\begin{equation}
    \begin{aligned}
        C_\psi(\delta)&=\frac{1}{E}\sum_{p=0}^{P-1}\sum_{e=1}^{E}
        h_{p,e}U_{(p+\delta)\bmod P,e},\\
        S_\psi(\mathbf{x},B)&=
        \log\!\left[\frac{1}{P}\sum_{\delta=0}^{P-1}
        \exp\bigl(C_\psi(\delta)\bigr)\right],
    \end{aligned}
    \label{eq:critic_score}
\end{equation}
where $B$ is the beat grid and $\psi$ contains the mixing weights and template.
Windows with fewer than three valid intervals receive zero score.
A cyclic shift of the phase profile permutes the candidate offsets in \cref{eq:critic_score} and leaves the score unchanged.
Thus, the critic can favor repeatable phase organization at different global offsets, consistent with \cref{sec:bpl}.

\subsection{Learning rhythmic correspondence}
\label{sec:critic_training}

We train on eight-second real FineDance training clips, holding motion fixed while ranking its original beat grid above negative grids.
Each clip has two negatives of each type: temporal drift, tempo warping, and other-song grids with beat count differing by at most one.
Drift is generated by a mean-centered AR(1) perturbation of beat times, with standard deviation 0.1--0.35 beats and correlation coefficient 0--0.9.
Tempo warping scales beat times about the grid's center by factors $1\pm a$, where $a$ is sampled from $[0.05,0.15]$.
When no eligible other-song grid is available in a batch, we substitute a drifted grid.

We minimize the mean pairwise logistic loss $\operatorname{softplus}[S_\psi(\mathbf{x},B^-)-S_\psi(\mathbf{x},B)]$ over training clips and negative grids, favoring the original grid.
We hold out approximately 10\% of training songs and select the checkpoint with the highest mean pairwise accuracy across negative types.
Optimization uses AdamW for 20 epochs, batch size 256, and a peak learning rate of $10^{-2}$ with a one-cycle schedule.

% Declare the comparison table early so it can accompany the experiment text.
\begin{table*}[t]
    \centering
    \caption{\textbf{Comparison on FineDance.} Bold and underline indicate the best and second-best model scores within each column, excluding real dance. FSR is in percent. $\mathrm{VA}_{60}$ is the mean raw MLLM alignment rating (1--5) on 60 shared clips with valid ratings and in-frame motion for all five methods.}
    \label{tab:finedance_main}
    \small
    \setlength{\tabcolsep}{3pt}
    \begin{tabular*}{\linewidth}{@{\extracolsep{\fill}}lrrrrrrrrrrr@{}}
        \toprule
        Method & \multicolumn{4}{c}{Music--motion coupling} & \multicolumn{4}{c}{Motion quality} & \multicolumn{3}{c}{Motion diversity} \\
        \cmidrule(lr){2-5} \cmidrule(lr){6-9} \cmidrule(lr){10-12}
         & BPL$\uparrow$ & IMC$\uparrow$ & BAS$\uparrow$ & $\mathrm{VA}_{60}\!\uparrow$ & $\mathrm{FID}_k\!\downarrow$ & $\mathrm{FID}_g\!\downarrow$ & $\mathrm{FID}_s\!\downarrow$ & FSR$\downarrow$ & $\mathrm{DIV}_k\!\uparrow$ & $\mathrm{DIV}_g\!\uparrow$ & $\mathrm{DIV}_s\!\uparrow$ \\
        \midrule
        Real dance & 0.459 & 0.219 & 0.201 & --- & --- & --- & --- & 6.4 & 9.94 & 7.54 & 6.11 \\
        \midrule
        LODGE & 0.298 & 0.206 & 0.226 & 2.97 & 50.00 & 35.52 & 10.70 & \textbf{3.2} & 5.67 & 4.96 & 4.64 \\
        MEGADance & 0.279 & 0.045 & 0.226 & 2.88 & 50.00 & \textbf{13.02} & 2.50 & 10.1 & 6.23 & 6.27 & 5.90 \\
        MACE-Dance & 0.304 & 0.055 & \underline{0.229} & \underline{2.98} & \underline{17.83} & 25.09 & \underline{1.55} & 16.5 & \textbf{10.30} & \textbf{8.09} & \textbf{6.24} \\
        FlowerDance & \underline{0.371} & \underline{0.219} & \textbf{0.232} & 2.50 & 29.73 & \underline{19.59} & 1.99 & \underline{8.9} & 8.42 & \underline{7.18} & 5.99 \\
        \midrule
        MMC-Dance (ours) & \textbf{0.392} & \textbf{0.223} & 0.222 & \textbf{3.07} & \textbf{17.34} & 19.84 & \textbf{1.44} & 13.4 & \underline{9.02} & 6.74 & \underline{6.10} \\
        \bottomrule
    \end{tabular*}
\end{table*}

\subsection{Guided diffusion sampling}
\label{sec:guided_sampling}

At diffusion step $s$, the locally conditioned generator predicts a clean motion sequence $\widehat z_0$ in its normalized motion representation.
Differentiable forward kinematics $\mathcal{F}$ maps this prediction to joints.
In eight-second windows $\mathcal{W}$ with four-second stride, we contrast the original grid with three other-song or other-take grids selected by closest beat count:
\begin{equation}
    \begin{aligned}
        D_w(z)&=S_\psi(\mathcal{F}(z)_w,B_w)\\
        &\quad-\frac{1}{3}\sum_{\ell=1}^{3}
        S_\psi(\mathcal{F}(z)_w,B^-_{\ell,w}),\\
        \mathcal{G}(z)&=\frac{1}{|\mathcal{W}|}\sum_{w\in\mathcal{W}}D_w(z).
    \end{aligned}
    \label{eq:critic_guidance}
\end{equation}
Gradients pass through the critic and forward kinematics to the clean-motion prediction.

To discourage whole-body rotation jitter, a projection $\Pi$ zeros the critic-guidance gradient on the six root-rotation channels before normalization.
The generator still predicts the underlying root rotation.
Motion-dependent gain reduces corrections in relatively still passages.
We set $w_t=\min(1,v_t/v_{\mathrm{ref}})$, where $v_t$ is predicted mean pelvis-relative joint speed in metres per second, Gaussian-smoothed with an eight-frame standard deviation.
We update
\begin{equation}
    \begin{aligned}
        g&=\Pi\nabla_z\mathcal{G}(z)\big|_{z=\widehat z_0},\\
        \widehat z'_{0,t}&=\widehat z_{0,t}
        +\eta w_t\frac{g_t}{\max(\operatorname{RMS}(g),\epsilon)},
    \end{aligned}
    \label{eq:guided_prediction}
\end{equation}
where gradient RMS is computed over the full sequence and motion channels, and $w_t$ is treated as constant during differentiation.
We use $\eta=0.003$ and $v_{\mathrm{ref}}=0.49$ m/s.

We then correct foot motion using the generator's unnormalized contact predictions above 0.95.
The loss $\mathcal{L}_{\mathrm{foot}}$ sums squared world-space foot displacements, weighted by the binary contact mask at each displacement's starting frame, over all feet and consecutive frames, divided by $T-1$ for $T$ frames.
We optimize the normalized clean-motion prediction with ten gradient-descent steps of size $0.1\mathcal{L}_{\mathrm{foot}}/\max(\|\nabla_z\mathcal{L}_{\mathrm{foot}}\|_2^2,\epsilon)$.
We then recompute the noise estimate from the corrected prediction and continue diffusion sampling.
We use 50 sampling steps and apply guidance and foot correction at diffusion indices $s\leq600$.

\section{Experiments}
\label{sec:experiments}

\begin{table*}[t]
    \centering
    \caption{\textbf{Music specificity on FineDance.} Real dance, released MACE-Dance, FlowerDance, and MMC-Dance use identical tempo-matched mismatches. We average generated samples within each excerpt, then excerpts within each of 19 equally weighted songs. $\Delta$ is the original-minus-mismatched advantage with a 95\% song-bootstrap confidence interval (100,000 resamples). $p$ is the unadjusted one-sided exact sign-flip value for $\Delta>0$; \textbf{Yes} requires a positive advantage and $p<0.05$; \textbf{No} means insufficient evidence.}
    \label{tab:coupling_finedance}
    \begin{tabular*}{\linewidth}{@{\extracolsep{\fill}}p{0.95in}rrrrrc@{}}
        \toprule
Motion source & Original & Mismatched & $\Delta$ & 95\% CI & $p$ & \shortstack{Advantage\\detected?} \\
        \midrule
        \multicolumn{7}{l}{\textbf{Beat-Phase Locking (BPL)}} \\
        Real Dance & 0.459 & 0.420 & $+0.039$ & $[+0.013,\,+0.065]$ & 0.0055 & Yes \\
        MACE-Dance & 0.304 & 0.305 & $-0.001$ & $[-0.006,\,+0.004]$ & 0.6509 & No \\
        FlowerDance & 0.371 & 0.365 & $+0.007$ & $[-0.007,\,+0.022]$ & 0.2148 & No \\
        MMC-Dance & 0.392 & 0.367 & $+0.025$ & $[+0.013,\,+0.039]$ & 0.0003 & Yes \\
        \midrule
        \multicolumn{7}{l}{\textbf{Intensity--Motion Coupling (IMC)}} \\
        Real Dance & 0.219 & 0.092 & $+0.127$ & $[+0.015,\,+0.228]$ & 0.0196 & Yes \\
        MACE-Dance & 0.055 & 0.057 & $-0.001$ & $[-0.041,\,+0.036]$ & 0.5280 & No \\
        FlowerDance & 0.219 & 0.073 & $+0.147$ & $[+0.030,\,+0.253]$ & 0.0120 & Yes \\
        MMC-Dance & 0.223 & 0.102 & $+0.121$ & $[+0.016,\,+0.227]$ & 0.0217 & Yes \\
        \bottomrule
    \end{tabular*}
\end{table*}

\subsection{Experimental setup}
\label{sec:experimental_setup}

We evaluate 84 FineDance excerpts from 19 songs, each lasting 34 seconds, using 24-joint SMPL motion at 30 frames per second.
For BPL, IMC, and music-specificity comparisons, we average generated samples within excerpts, then excerpts within equally weighted songs.
We compare released MACE-Dance~\cite{yang2026mace}, LODGE~\cite{li2024lodge}, MEGADance~\cite{yang2025megadance}, and FlowerDance~\cite{yang2025flowerdance} using their released checkpoints; MEGADance's evaluated inference is deterministic.
MACE-Dance is our primary reference because shared generator weights and motion representation enable direct assessment of MMC-Dance's modifications.

We report Fr\'echet distance (FID) and diversity (DIV) in kinetic ($k$), geometric ($g$), and genre-classifier style ($s$) feature spaces.
Style features follow MEGADance's classifier and preprocessing, normalized by real test-motion statistics.
Local FID and DIV estimates average run-wise values.
Foot-skating ratio (FSR) pools outputs using LODGE's implementation and is reported as a percentage.

\subsection{Comparison with existing methods}
\label{sec:finedance_comparison}

% Queue the temporal examples early so they accompany the comparison discussion.
\begin{figure*}[t]
    \centering
    \includegraphics[width=\linewidth]{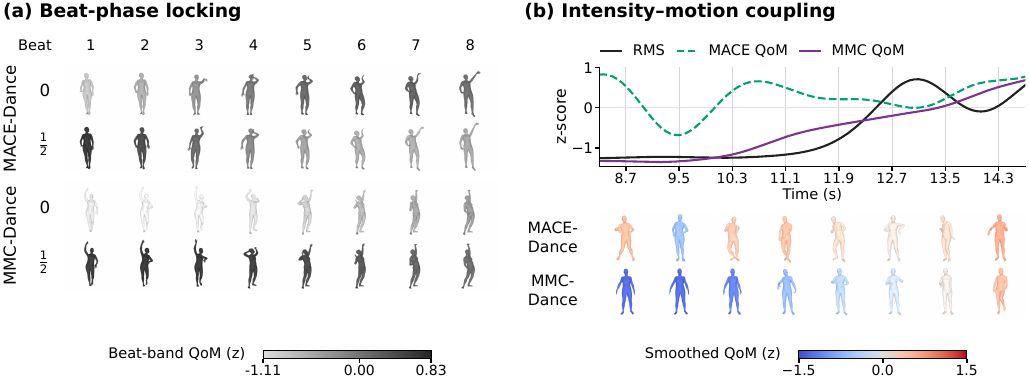}
    \caption{\textbf{Selected temporal comparisons with MACE-Dance.} (a) Song 143, slice 7: poses at beat and half-beat phases over eight beats; darker shading denotes higher beat-band QoM, using a shared linear scale. (b) Song 198, slice 0: audio RMS (black), MACE-Dance QoM (green dashed), and MMC-Dance QoM (purple solid), smoothed with $\sigma=0.5$ s and standardized over the clip. Body color indicates smoothed QoM.}
    \label{fig:coupling_examples}
\end{figure*}

In \cref{tab:finedance_main}, MMC-Dance achieves the highest BPL and IMC point estimates among the compared methods.
BPL increases from MACE-Dance's \textbf{0.304 to 0.392}, closing approximately 57\% of the gap to real dance (0.459); IMC increases from \textbf{0.055 to 0.223}, compared with 0.219 for real dance.
FlowerDance is the strongest competing method on both measures (BPL 0.371, IMC 0.219).
MMC-Dance also improves kinetic FID from 17.83 to 17.34 and style FID from 1.55 to 1.44.
Paired testing confirms its BPL gain over MACE-Dance ($p<0.001$); the remaining cross-method table rankings describe point estimates.

Coupling improves alongside reduced foot skating, with FSR falling from MACE-Dance's 16.5\% to 13.4\%, although LODGE and FlowerDance score lower.
Kinetic and geometric diversity (9.02 and 6.74) remain below MACE-Dance's reported values (10.30 and 8.09).
BAS also decreases from 0.229 to 0.222, illustrating that discrete beat alignment and continuous coupling can rank methods differently.

\paragraph{Beat-band audit.}
\label{sec:band_audit}
MMC-Dance's BPL gains retain substantial beat-band strength, addressing the weak-component behavior of synthetic bounce.
We measure $r_{\mathrm{band}}=\operatorname{Var}_{\mathcal{T}}(q_b)/\max[\operatorname{Var}_{\mathcal{T}}(q),10^{-30}]$ using BPL's filter and scoring window.
Mean fractions are 3.82\%/4.25\% on FineDance/Motorica, versus MACE-Dance's 3.78\%/4.13\% and real dance's 5.52\%/5.39\%.
No averaged MMC-Dance or MACE-Dance clip falls below its dataset's real-dance fifth-percentile threshold (0.1406\%/0.6355\%).
Paired BPL gains are $\boldsymbol{+0.088/+0.099}$ (95\% CIs $[0.061,0.116]/[0.079,0.120]$), both $p<0.001$.
Band-fraction differences are $+0.04/+0.12$ percentage points ($p=0.8629/0.5797$): phase consistency increases without a detectable change in component strength.
The audit averages outputs within excerpts, then clips within equally weighted songs/pieces; intervals and two-sided sign-flip tests use 10,000 unit resamples/assignments.

% Retained rows use archived evidence; FlowerDance uses motorica_main_table.json
% from the evaluation branch at commit 24684f1.
\begin{table*}[t]
\centering
\caption{\textbf{Transfer to Motorica audio without fine-tuning.} All generators use FineDance-trained checkpoints. BPL/IMC measure coupling; kinetic FID/DIV use the shared 21-joint body and real Motorica reference. FSR is in percent. Bold and underlining mark the best and second-best generated values, with real dance as an unranked reference. MMC-Dance's paired BPL gain over MACE-Dance has $p<0.001$; other rankings are descriptive.}
\label{tab:motorica_transfer}
\small
\begin{tabular*}{\linewidth}{@{\extracolsep{\fill}}lrrrrrr@{}}
\toprule
Method & BPL$\uparrow$ & IMC$\uparrow$ & BAS$\uparrow$ & $\mathrm{FID}_k\downarrow$ & FSR$\downarrow$ & $\mathrm{DIV}_k\uparrow$ \\
\midrule
Real dance & 0.420 & 0.180 & 0.242 & --- & 8.3 & 10.26 \\
\midrule
LODGE & 0.290 & 0.149 & \underline{0.256} & 115.26 & \textbf{1.5} & 3.46 \\
MEGADance & 0.285 & 0.026 & \textbf{0.259} & 85.82 & 9.5 & 4.76 \\
MACE-Dance & 0.296 & 0.048 & 0.243 & \textbf{72.85} & 10.7 & \textbf{7.71} \\
FlowerDance & \underline{0.351} & \underline{0.210} & 0.226 & 192.96 & \underline{2.7} & 2.78 \\
MMC-Dance (ours) & \textbf{0.395} & \textbf{0.235} & 0.236 & \underline{81.06} & 6.5 & \underline{6.58} \\
\bottomrule
\end{tabular*}
\end{table*}

\paragraph{Cross-dataset transfer.}
\label{sec:motorica_transfer}
FineDance-trained MMC-Dance improves BPL from 0.296 to 0.395 on Motorica audio without fine-tuning ($p<0.001$; \cref{tab:motorica_transfer}).
IMC rises from 0.048 to 0.235 and FSR falls from 10.7\% to 6.5\%.
These coupling gains accompany higher kinetic FID (72.85 to 81.06) and lower diversity (7.71 to 6.58), identifying the transfer setting's quality tradeoff.
FlowerDance is the strongest competing method on both coupling measures (BPL 0.351, IMC 0.210), while its FSR is lower at 2.7\%.

The Motion Expert and critic retain FineDance-trained weights, conditioning on native audio from the 289 validation excerpts.
Motorica motion is converted from centimetres to metres and downsampled from 120 to 30 fps; generated motion remains 24-joint SMPL.
Kinetic quality features use the shared 21-joint body, whereas coupling uses each representation's mean-joint QoM; generated-method comparisons share the same representation.
Genre labels retain hiphop, popping, locking, and jazz, with Krump mapped to Urban and Charleston/Tap to Jazz.
Outputs are averaged within excerpts and then equally weighted pieces, using matching take/offset lists for MACE-Dance and MMC-Dance and the audit's paired BPL inference.
Other Motorica comparisons are descriptive.

\paragraph{Music specificity.}
\Cref{tab:coupling_finedance} uses identical mismatches and paired song-level inference across sources.
MMC-Dance advantage tests are one-sided; differences of advantages are two-sided, with unadjusted $p$-values.
MMC-Dance establishes significant original-music advantages on both metrics, alongside real dance; released MACE-Dance has no detectable advantage under these controls.
MMC-Dance's advantages are $+0.025$ BPL and $+0.121$ IMC ($p=0.0003$ and $p=0.0217$).
FlowerDance also shows an IMC advantage ($+0.147$, $p=0.0120$), while its BPL advantage is inconclusive ($+0.007$, $p=0.2148$).
MMC-Dance's paired increases over MACE-Dance are $+0.026$ BPL (95\% CI $[0.014,\,0.040]$) and $+0.122$ IMC ($[0.037,\,0.210]$), with two-sided $p=0.0001$ and $p=0.0155$.

\paragraph{Qualitative comparison.}
\Cref{fig:coupling_examples} illustrates more consistent local beat-phase organization and an intensity passage where MMC-Dance QoM follows rising RMS.

\begin{table*}[t]
    \centering
    \caption{\textbf{Component ablations on FineDance.} Variants use matched generation noise and the main comparison's output-averaging protocol. Bold and underline indicate the best and second-best scores among the full method and its ablations. Ties at the reported precision share highlighting. FSR is in percent.}
    \label{tab:finedance_ablation}
    \small
    \begin{tabular*}{\linewidth}{@{\extracolsep{\fill}}lrrrrrrrrrr@{}}
        \toprule
        Variant & \multicolumn{3}{c}{Music--motion coupling} & \multicolumn{4}{c}{Motion quality} & \multicolumn{3}{c}{Motion diversity} \\
        \cmidrule(lr){2-4} \cmidrule(lr){5-8} \cmidrule(lr){9-11}
         & BPL$\uparrow$ & IMC$\uparrow$ & BAS$\uparrow$ & $\mathrm{FID}_k\!\downarrow$ & $\mathrm{FID}_g\!\downarrow$ & $\mathrm{FID}_s\!\downarrow$ & FSR$\downarrow$ & $\mathrm{DIV}_k\!\uparrow$ & $\mathrm{DIV}_g\!\uparrow$ & $\mathrm{DIV}_s\!\uparrow$ \\
        \midrule
        MACE-Dance & 0.304 & 0.055 & 0.229 & 17.83 & 25.09 & 1.546 & 16.5 & 10.30 & 8.09 & 6.235 \\
        \midrule
        Full without gain & 0.385 & 0.189 & \textbf{0.230} & 19.91 & 26.35 & \underline{1.444} & 15.2 & 8.72 & 6.41 & \underline{6.102} \\
        Full without mask & \textbf{0.404} & 0.055 & \textbf{0.230} & \textbf{16.17} & 23.21 & 1.546 & \underline{12.2} & \textbf{10.05} & \textbf{8.07} & \textbf{6.235} \\
        Full without critic & 0.305 & 0.221 & 0.218 & 19.07 & \textbf{17.58} & \textbf{1.443} & \textbf{11.8} & 8.93 & \underline{6.81} & \underline{6.102} \\
        Full without foot correction & 0.369 & \textbf{0.225} & \underline{0.224} & \underline{17.10} & 25.72 & \underline{1.444} & 21.2 & 9.00 & 6.69 & \underline{6.102} \\
        Full without root constraint & 0.358 & 0.216 & 0.219 & 27.14 & 22.59 & \textbf{1.443} & 15.1 & \underline{9.51} & 6.72 & \underline{6.102} \\
        \midrule
        MMC-Dance (ours) & \underline{0.392} & \underline{0.223} & 0.222 & 17.34 & \underline{19.84} & \underline{1.444} & 13.4 & 9.02 & 6.74 & \underline{6.102} \\
        \bottomrule
    \end{tabular*}
\end{table*}

\subsection{Ablation studies}
\label{sec:ablations}

\Cref{tab:finedance_ablation} uses the same 84 excerpts and output-averaging protocol as the main comparison, with shared generation noise across variants.
BPL and IMC differences use 95\% paired bootstrap intervals from 5,000 resamples of the 19 songs.
The no-critic variant retains foot correction and sets the critic-update scale to $10^{-9}$, making its guidance negligible.

Masking and critic guidance contribute differently to coupling.
Removing the mask reduces IMC to 0.055 (difference $-0.167$, interval $[-0.271,-0.068]$); its BPL increases to 0.404, but the difference interval includes zero ($[-0.011,0.035]$).
Removing the critic reduces BPL from 0.392 to 0.305 (difference interval $[-0.112,-0.064]$), while IMC remains close to the full method at 0.221.

Motion-dependent gain helps retain intensity correspondence: removing it lowers IMC from 0.223 to 0.189 (difference interval $[-0.052,-0.018]$), while BPL changes from 0.392 to 0.385 and its difference interval includes zero ($[-0.015,0.002]$).
Removing the root-rotation constraint increases kinetic FID from 17.34 to 27.14 and reduces BPL to 0.358 (difference interval $[-0.047,-0.022]$).
Removing foot correction raises FSR from 13.4\% to 21.2\% and reduces BPL to 0.369 (difference interval $[-0.037,-0.010]$); its IMC difference interval includes zero.

\subsection{MLLM-based alignment assessment}
\label{sec:mllm_assessment}

We use TMD-Bench's unchanged Visual Audio Alignment prompt with Gemini 2.5 Pro as an automated perceptual alignment measure.
TMD-Bench reports agreement with human ratings on this dimension (Pearson $r=0.558$; \cite[App.~D.1]{yang2026tmdbench}), motivating our choice of judge.
Ratings are on a 1--5 scale for standardized rendered clips.

\Cref{tab:finedance_main} reports $\mathrm{VA}_{60}$, the clip-weighted mean rating on the same 60 clips with valid ratings and in-frame motion for all five methods under the shared rendering protocol.
Other baselines lack complete valid, in-frame coverage across all 84 excerpts, so we additionally report full-set ratings only for MACE-Dance and MMC-Dance, which have full paired coverage.
Each 34-second video uses its original audio, $1280\times720$ resolution, a common avatar, background, and lighting, and aligned starting positions.
A camera fitted to each MACE-Dance/MMC-Dance pair is reused for other methods; LODGE receives the recorded constant floor-height correction.
The judge receives method-anonymized filenames, samples at 24 fps, and produces one rating per video.
The shared subset contains 60 clips from 16 songs selected for valid ratings and in-frame motion across all five methods; its comparison is conditional on this shared-camera filtering.

MMC-Dance receives the highest shared-subset mean rating (3.07 versus MACE-Dance's 2.98), and scores \textbf{3.31 versus 3.08} on all 84 paired clips, complementing the continuous coupling measurements.

\section{Conclusion}
\label{sec:conclusion}

BPL and IMC measure complementary temporal relationships beyond discrete beat-event coincidence.
Both metrics detect original-music advantages on FineDance and Motorica, and their combination significantly outperforms BAS in four-way soundtrack identification.
Controlled perturbations establish sensitivity to temporal correspondence, while synthetic controls clarify the measured properties.
MMC-Dance translates these measurements into significant BPL and music-specificity gains on FineDance, with BPL gains transferring to Motorica audio without fine-tuning.
The beat-band audit supports the phase-consistency gains with substantial component strength, and an automated MLLM assessment assigns higher mean alignment ratings to MMC-Dance.

Future work will extend these measurements across metrical levels and temporal lags, relate them to human judgments, and further improve the coupling--diversity balance.

\section{LLM Usage Statement}
\label{sec:llm_usage}

OpenAI Codex assisted with manuscript organization, language editing, LaTeX preparation, and visualization code.
Anthropic Claude assisted with software development during the research process.
Gemini 2.5 Pro was also used for the automated visual--audio alignment assessment described in \cref{sec:mllm_assessment}.
The authors are responsible for the scientific claims, experimental results, and final manuscript.

% Keep floats out of the references without forcing a new page.
\FloatBarrier
{
    \small
    \bibliographystyle{ieeenat_fullname}
    \bibliography{main}

@inproceedings{li2021aichoreographer,
  author = {Li, Ruilong and Yang, Shan and Ross, David A. and Kanazawa, Angjoo},
  title = {{AI Choreographer}: Music Conditioned {3D} Dance Generation With {AIST++}},
  booktitle = {Proceedings of the IEEE/CVF International Conference on Computer Vision},
  pages = {13401--13412},
  year = {2021},
  url = {https://openaccess.thecvf.com/content/ICCV2021/html/Li_AI_Choreographer_Music_Conditioned_3D_Dance_Generation_With_AIST_ICCV_2021_paper.html}
}

@article{valle2021transflower,
  author = {Valle-P{\'e}rez, Guillermo and Henter, Gustav Eje and Beskow, Jonas and Holzapfel, Andre and Oudeyer, Pierre-Yves and Alexanderson, Simon},
  title = {{Transflower}: Probabilistic Autoregressive Dance Generation with Multimodal Attention},
  journal = {ACM Transactions on Graphics},
  volume = {40},
  number = {6},
  pages = {1--14},
  year = {2021},
  doi = {10.1145/3478513.3480570},
  url = {https://people.kth.se/~ghe/pubs/pdf/valle2021transflower.pdf}
}

@inproceedings{siyao2022bailando,
  author = {Siyao, Li and Yu, Weijiang and Gu, Tianpei and Lin, Chunze and Wang, Quan and Qian, Chen and Loy, Chen Change and Liu, Ziwei},
  title = {{Bailando}: {3D} Dance Generation by Actor-Critic {GPT} With Choreographic Memory},
  booktitle = {Proceedings of the IEEE/CVF Conference on Computer Vision and Pattern Recognition},
  pages = {11050--11059},
  year = {2022},
  url = {https://openaccess.thecvf.com/content/CVPR2022/papers/Siyao_Bailando_3D_Dance_Generation_by_Actor-Critic_GPT_With_Choreographic_Memory_CVPR_2022_paper.pdf}
}

@inproceedings{tseng2023edge,
  author = {Tseng, Jonathan and Castellon, Rodrigo and Liu, C. Karen},
  title = {{EDGE}: Editable Dance Generation From Music},
  booktitle = {Proceedings of the IEEE/CVF Conference on Computer Vision and Pattern Recognition},
  pages = {448--458},
  year = {2023},
  url = {https://openaccess.thecvf.com/content/CVPR2023/html/Tseng_EDGE_Editable_Dance_Generation_From_Music_CVPR_2023_paper.html}
}

@inproceedings{li2023finedance,
  author = {Li, Ronghui and Zhao, Junfan and Zhang, Yachao and Su, Mingyang and Ren, Zeping and Zhang, Han and Tang, Yansong and Li, Xiu},
  title = {{FineDance}: A Fine-grained Choreography Dataset for {3D} Full Body Dance Generation},
  booktitle = {Proceedings of the IEEE/CVF International Conference on Computer Vision},
  pages = {10234--10243},
  year = {2023},
  url = {https://openaccess.thecvf.com/content/ICCV2023/papers/Li_FineDance_A_Fine-grained_Choreography_Dataset_for_3D_Full_Body_Dance_ICCV_2023_paper.pdf}
}

@inproceedings{li2024lodge,
  author = {Li, Ronghui and Zhang, YuXiang and Zhang, Yachao and Zhang, Hongwen and Guo, Jie and Zhang, Yan and Liu, Yebin and Li, Xiu},
  title = {{Lodge}: A Coarse to Fine Diffusion Network for Long Dance Generation Guided by the Characteristic Dance Primitives},
  booktitle = {Proceedings of the IEEE/CVF Conference on Computer Vision and Pattern Recognition},
  pages = {1524--1534},
  year = {2024},
  url = {https://openaccess.thecvf.com/content/CVPR2024/html/Li_Lodge_A_Coarse_to_Fine_Diffusion_Network_for_Long_Dance_CVPR_2024_paper.html}
}

@inproceedings{huang2024beatit,
  author = {Huang, Zikai and Xu, Xuemiao and Xu, Cheng and Zhang, Huaidong and Zheng, Chenxi and Qin, Jing and He, Shengfeng},
  title = {{Beat-It}: Beat-Synchronized Multi-Condition {3D} Dance Generation},
  booktitle = {Computer Vision -- ECCV 2024},
  year = {2024},
  doi = {10.1007/978-3-031-72655-2_16},
  url = {https://www.ecva.net/papers/eccv_2024/papers_ECCV/html/2909_ECCV_2024_paper.php}
}

@inproceedings{yang2026tmdbench,
  author = {Yang, Xiaoda and Zhang, Majun and Pan, Changhao and Huang, Nick and Yuguang, Yang and Zhuo, Fan and Zhou, Pengfei and Zhou, Jin and Shan, Sizhe and Yang, Shan and Yang, Miles and You, Yang and Zhao, Zhou},
  title = {{TMD-Bench}: A Multi-Level Evaluation Paradigm for Music-Dance Co-Generation},
  booktitle = {Proceedings of the 43rd International Conference on Machine Learning},
  series = {Proceedings of Machine Learning Research},
  volume = {306},
  pages = {147062--147084},
  publisher = {PMLR},
  year = {2026},
  url = {https://proceedings.mlr.press/v306/yang26dl.html}
}

@inproceedings{yang2025megadance,
  author = {Yang, Kaixing and Tang, Xulong and Peng, Ziqiao and Hu, Yuxuan and He, Jun and Liu, Hongyan},
  title = {{MEGADance}: Mixture-of-Experts Architecture for Genre-Aware {3D} Dance Generation},
  booktitle = {Advances in Neural Information Processing Systems},
  volume = {38, Main Conference},
  pages = {10947--10969},
  publisher = {Curran Associates, Inc.},
  year = {2025},
  doi = {10.52202/085713-0366},
  url = {https://proceedings.neurips.cc/paper_files/paper/2025/hash/102bd3c1076dfe98043b19340ac44e08-Abstract-Conference.html}
}

@inproceedings{yang2026mace,
  author = {Yang, Kaixing and Zhu, Jiashu and Tang, Xulong and Peng, Ziqiao and Zhang, Xiangyue and Wang, Puwei and Wu, Jiahong and Chu, Xiangxiang and Liu, Hongyan and He, Jun},
  title = {{MACE-Dance}: Motion-Appearance Cascaded Experts for Music-Driven Dance Video Generation},
  booktitle = {ACM SIGGRAPH 2026 Conference Papers},
  pages = {1--12},
  year = {2026},
  doi = {10.1145/3799902.3811202},
  url = {https://arxiv.org/abs/2512.18181}
}

@article{zhou2023mdsc,
  author = {Zhou, Zixiang and Li, Weiyuan and Wang, Baoyuan},
  title = {{MDSC}: Towards Evaluating the Style Consistency Between Music and Dance},
  journal = {arXiv preprint arXiv:2309.01340},
  year = {2023},
  url = {https://arxiv.org/abs/2309.01340}
}

@inproceedings{yang2024beatdance,
  author = {Yang, Kaixing and Zhou, Xukun and Tang, Xulong and Diao, Ran and Liu, Hongyan and He, Jun and Fan, Zhaoxin},
  title = {{BeatDance}: A Beat-Based Model-Agnostic Contrastive Learning Framework for Music-Dance Retrieval},
  booktitle = {Proceedings of the 2024 International Conference on Multimedia Retrieval},
  pages = {11--19},
  year = {2024},
  url = {https://github.com/XulongT/BeatDance}
}

@article{gao2026chorediffusion,
  author = {Gao, Yufei and Wu, Qian and Zhu, Shuliang and He, Keren and Weng, Wei and Zhou, Jinjia},
  title = {{ChoreDiffusion}: Beat-Aware Diffusion for Music-to-Dance Generation},
  journal = {Information},
  volume = {17},
  number = {8},
  pages = {808},
  year = {2026},
  doi = {10.3390/info17080808},
  url = {https://www.mdpi.com/2078-2489/17/8/808}
}

@article{burger2014hunting,
  author = {Burger, Birgitta and Thompson, Marc R. and Luck, Geoff and Saarikallio, Suvi H. and Toiviainen, Petri},
  title = {Hunting for the Beat in the Body: On Period and Phase Locking in Music-Induced Movement},
  journal = {Frontiers in Human Neuroscience},
  volume = {8},
  pages = {903},
  year = {2014},
  doi = {10.3389/fnhum.2014.00903},
  url = {https://www.frontiersin.org/journals/human-neuroscience/articles/10.3389/fnhum.2014.00903/full}
}

@article{toiviainen2022embodied,
  author = {Toiviainen, Petri and Carlson, Emily},
  title = {Embodied Meter Revisited: Entrainment, Musical Content, and Genre in Music-Induced Movement},
  journal = {Music Perception},
  volume = {39},
  number = {3},
  pages = {249--267},
  year = {2022},
  doi = {10.1525/mp.2022.39.3.249},
  url = {https://jyx.jyu.fi/bitstream/handle/123456789/79777/1/mp.2022.39.3.249.pdf}
}

@article{su2016sensorimotor,
  author = {Su, Yi-Huang},
  title = {Sensorimotor Synchronization with Different Metrical Levels of Point-Light Dance Movements},
  journal = {Frontiers in Human Neuroscience},
  volume = {10},
  pages = {186},
  year = {2016},
  doi = {10.3389/fnhum.2016.00186},
  url = {https://pmc.ncbi.nlm.nih.gov/articles/PMC4846664/}
}

@article{poikonen2018naturalistic,
  author = {Poikonen, Hanna and Toiviainen, Petri and Tervaniemi, Mari},
  title = {Naturalistic Music and Dance: Cortical Phase Synchrony in Musicians and Dancers},
  journal = {PLOS ONE},
  volume = {13},
  number = {4},
  pages = {e0196065},
  year = {2018},
  doi = {10.1371/journal.pone.0196065},
  url = {https://journals.plos.org/plosone/article?id=10.1371/journal.pone.0196065}
}

@article{burger2013influences,
  author = {Burger, Birgitta and Thompson, Marc R. and Luck, Geoff and Saarikallio, Suvi and Toiviainen, Petri},
  title = {Influences of Rhythm- and Timbre-Related Musical Features on Characteristics of Music-Induced Movement},
  journal = {Frontiers in Psychology},
  volume = {4},
  pages = {183},
  year = {2013},
  doi = {10.3389/fpsyg.2013.00183},
  url = {https://www.frontiersin.org/journals/psychology/articles/10.3389/fpsyg.2013.00183/full}
}

@article{vandyck2013bass,
  author = {Van Dyck, Edith and Moelants, Dirk and Demey, Michiel and Deweppe, Alexander and Coussement, Pieter and Leman, Marc},
  title = {The Impact of the Bass Drum on Human Dance Movement},
  journal = {Music Perception},
  volume = {30},
  number = {4},
  pages = {349--359},
  year = {2013},
  doi = {10.1525/mp.2013.30.4.349},
  url = {https://backoffice.biblio.ugent.be/download/3192372/6990908}
}

@article{solberg2017pleasurable,
  author = {Solberg, Ragnhild Torvanger and Jensenius, Alexander Refsum},
  title = {Pleasurable and Intersubjectively Embodied Experiences of Electronic Dance Music},
  journal = {Empirical Musicology Review},
  volume = {11},
  number = {3--4},
  pages = {301--318},
  year = {2017},
  doi = {10.18061/emr.v11i3-4.5023},
  url = {https://emusicology.org/article/id/4725/download/pdf/}
}

@article{alexanderson2023listen,
  author = {Alexanderson, Simon and Nagy, Rajmund and Beskow, Jonas and Henter, Gustav Eje},
  title = {Listen, Denoise, Action! Audio-Driven Motion Synthesis with Diffusion Models},
  journal = {ACM Transactions on Graphics},
  volume = {42},
  number = {4},
  pages = {44:1--44:20},
  year = {2023},
  doi = {10.1145/3592458}
}

@inproceedings{yang2025flowerdance,
  author = {Yang, Kaixing and Tang, Xulong and Peng, Ziqiao and Zhang, Xiangyue and Chen, Chubin and Zhou, Xukun and Wang, Puwei and Liu, Hongyan and He, Jun},
  title = {{FlowerDance}: {MeanFlow} for Efficient and Refined {3D} Dance Generation},
  booktitle = {Computer Vision -- ECCV 2026},
  series = {Lecture Notes in Computer Science},
  volume = {17054},
  pages = {56--74},
  publisher = {Springer},
  year = {2026},
  doi = {10.1007/978-3-032-37258-1_4},
  url = {https://link.springer.com/chapter/10.1007/978-3-032-37258-1_4}
}
}

\end{document}